\documentclass[10pt,twocolumn,letterpaper]{article}

\usepackage[pagenumbers]{cvpr} %

\usepackage{graphicx}
\usepackage{algorithm}
\usepackage{algpseudocode}
\usepackage[normalem]{ulem}
\usepackage{wrapfig}
\usepackage{needspace}
\usepackage{caption}
\usepackage{booktabs}
\usepackage{multirow}
\usepackage{makecell}
\usepackage{tabu}
\usepackage{xcolor}
\usepackage{colortbl}
\usepackage{adjustbox}
\usepackage{pifont}

\newcommand{\up}[1]{\textcolor{green!60!black}{$\uparrow$#1}}
\newcommand{\down}[1]{\textcolor{red}{$\downarrow$#1}}

\definecolor{gtrblue}{HTML}{47B1E1}

\definecolor{DarkGreen}{rgb}{0.0,0.5,0.0}
\definecolor{DarkBlue}{rgb}{0.0,0.0,0.7}
\usepackage{url}
\usepackage{float}
\usepackage{placeins}

\newcommand{\ours}{H2-DETR}

\usepackage{stfloats}

\definecolor{cvprblue}{rgb}{0.21,0.49,0.74}
\usepackage[pagebackref,breaklinks,colorlinks,allcolors=cvprblue]{hyperref}

\def\confName{CVPR}
\def\confYear{2027}

\title{H2-DETR: Hierarchical Hybrid Vision Transformer for Real-Time Object Detection}

\author{
Longfei Liu$^{1*}$ \qquad
Yuting Li$^{2,3*}$ \qquad
Zhe Feng$^{1}$ \qquad
Ke Ye$^{3}$ \qquad
Shixiong Kai$^{3}$ \\
Dexiong Chen$^{4}$ \qquad
Weiran Huang$^{2}$ \qquad
Xuanlong Yu$^{1}$ \qquad
Xi Shen$^{1\dagger}$ \\[4pt]
$^{1}$~Intellindust AI Lab \quad $^{2}$~Shanghai Jiao Tong University \quad $^{3}$~Huawei Noah's Ark Lab \\
$^{4}$~The Hong Kong University of Science and Technology (Guangzhou) \\\\
Code: \url{https://intellindust-ai-lab.github.io/projects/H2-DETR/}.}

\begin{document}
\setcounter{figure}{-1}

\twocolumn[{
\maketitle
\vspace{-0.45cm}
\captionsetup{type=figure}
\noindent
\begin{minipage}{\hsize}
  \centering

  \begin{minipage}[c]{0.45\linewidth}
    \centering
    \begin{subfigure}{\linewidth}
      \centering
      \includegraphics[width=\linewidth]{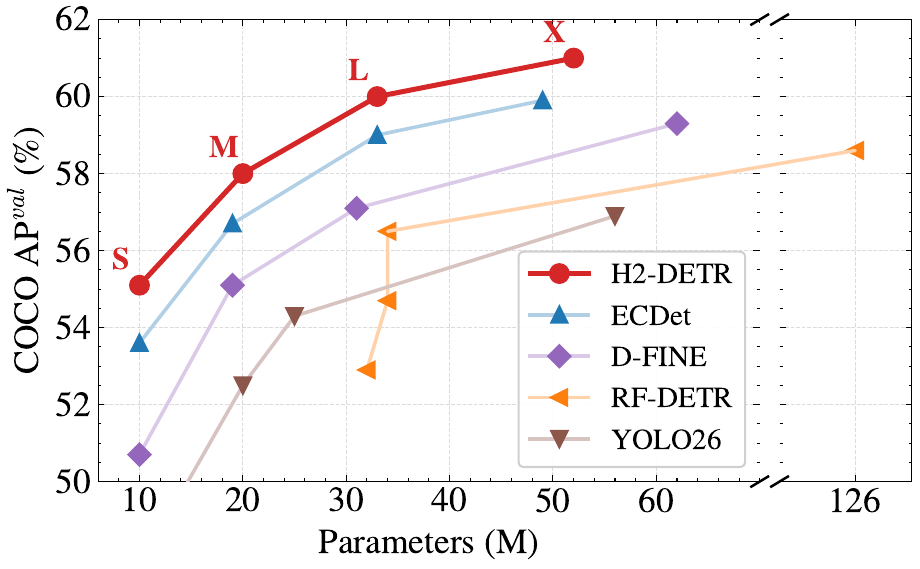}
      \caption{Parameters vs.\ AP}
      \label{fig:teaser_params}
    \end{subfigure}
  \end{minipage}\hfill
  \begin{minipage}[c]{0.48\linewidth}
    \centering
    \begin{subfigure}{\linewidth}
      \centering
      \includegraphics[width=\linewidth]{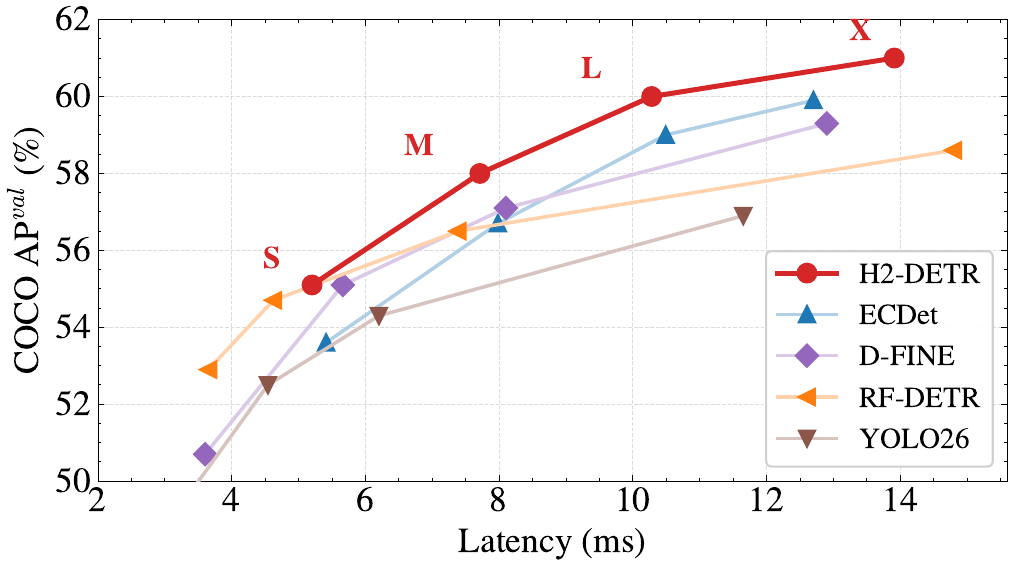}
      \caption{Latency vs.\ AP}
      \label{fig:teaser_latency}
    \end{subfigure}
  \end{minipage}

  \par\vspace{1ex}

  \begin{minipage}[c]{0.48\linewidth}
    \centering
    \begin{subfigure}{\linewidth}
      \centering
      \includegraphics[width=\linewidth]{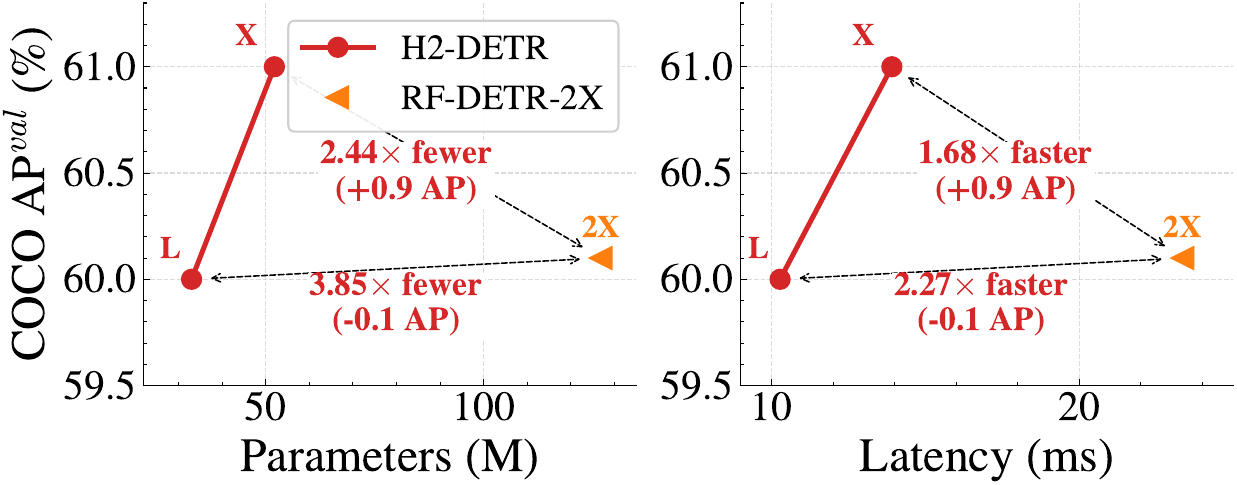}
      \caption{Comparison with RF-DETR~\citep{robinson2025rf}, which achieves 60 AP on COCO}
      \label{fig:teaser_rf}
    \end{subfigure}
  \end{minipage}\hfill
  \begin{minipage}[c]{0.48\linewidth}
    \centering
    \begin{subfigure}{\linewidth}
      \centering
      \includegraphics[width=\linewidth]{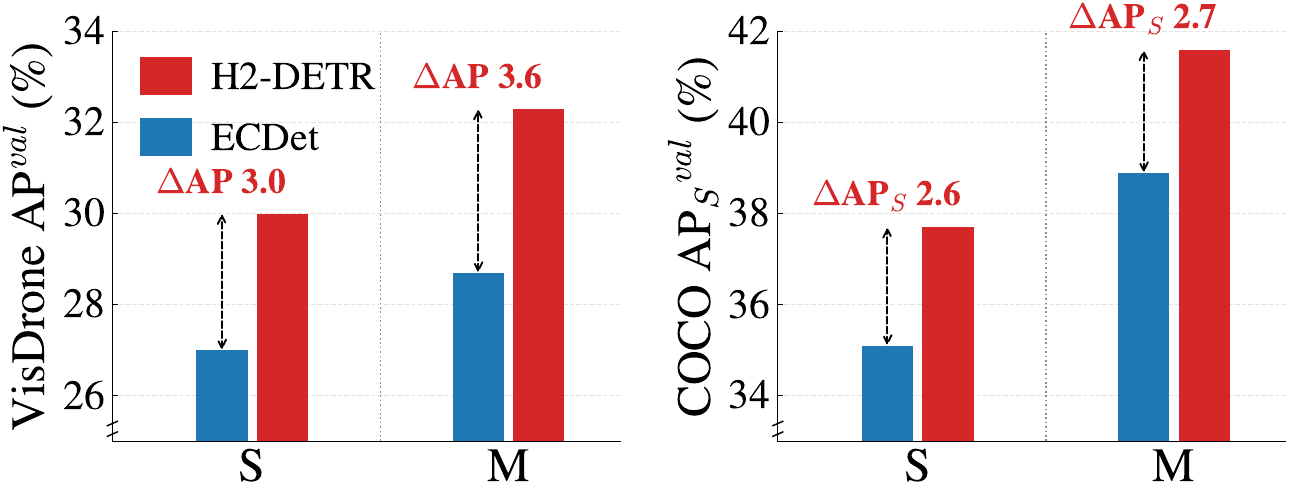}
      \caption{Comparison with ECDet~\citep{liu2026edgecrafter} on small-object detection}
      \label{fig:teaser_small}
    \end{subfigure}
  \end{minipage}

\end{minipage}
\vspace{-0.2cm}
\captionof{figure}{\textbf{Comparison with SOTA real-time object detectors on COCO~\citep{lin2014microsoft} \texttt{val2017} and VisDrone2019~\cite{zhu2021detection} \texttt{val}.} For COCO, all models report results obtained with Objects365 pretraining. AP$_S$ denotes AP for small objects. Latency is measured on an NVIDIA T4 GPU with batch size 1 using FP16 precision and TensorRT.}
\label{fig:teaser}
}
\vspace{5pt}]

\begingroup
\renewcommand{\thefootnote}{\fnsymbol{footnote}}
\footnotetext[1]{Equal contribution. \quad
$^{\dagger}$Corresponding author.}
\endgroup
\begin{abstract}
Distillation from large pretrained vision transformers (ViTs) has made compact ViT backbones competitive for real-time object detection. Yet among the real-time DETRs we compare, ViT-based models tend to lag behind their CNN-based counterparts on small objects at comparable overall accuracy. This gap motivates us to rethink the feature hierarchy of compact ViTs, given the importance of multi-scale representations, particularly high-resolution features, for small-object detection. We introduce \textbf{H2-DETR}, a real-time detector built upon a hierarchical hybrid ViT backbone, which learns fine-scale features directly through high-resolution convolutions and uses global self-attention at coarser resolutions to capture context efficiently. To distill this multi-scale backbone from a plain ViT teacher operating on a single spatial grid, we interpolate features from multiple backbone stages to a common spatial resolution and jointly align them with those of the teacher. On VisDrone, where small objects predominate, the small and medium variants improve AP over ECDet by 3.0 and 3.6 points, respectively. H2-DETR establishes a new state of the art in real-time object detection on COCO. With Objects365 pretraining, H2-DETR improves COCO small-object AP (AP$_S$) over ECDet by 2.1--3.0 points across four model sizes. Notably, H2-DETR-X achieves 61.0 box AP on COCO, surpassing RF-DETR-2X by 0.9 points with only 41\% as many parameters and $1.68\times$ faster inference speed. It also achieves 51.1 mask AP on COCO instance segmentation, surpassing all existing real-time methods.
\end{abstract}
    
\section{Introduction}
\label{sec:intro}

\begin{figure}[t]
  \centering
  \includegraphics[width=\linewidth]{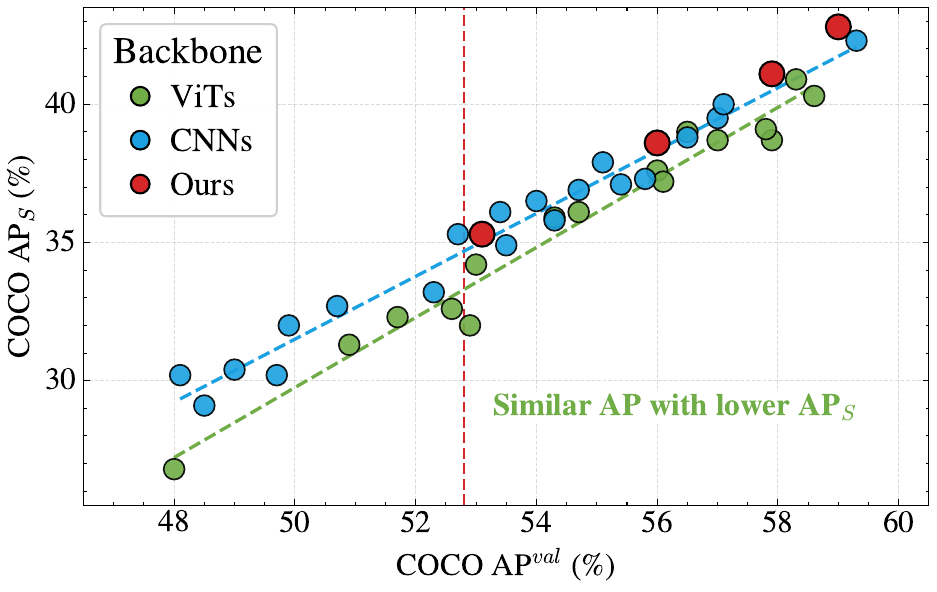}
\caption{\textbf{Overall AP versus small object AP$_S$ on COCO~\citep{lin2014microsoft} \texttt{val2017}, considering DETRs only.} Colors indicate backbone types, with \textcolor{DarkGreen}{green}, \textcolor{DarkBlue}{blue}, and \textcolor{red}{red} representing ViTs, CNNs, and Ours, respectively. Dashed lines show least-squares fits for each group.}
   \label{fig:aps}
\end{figure}

The YOLO family~\citep{redmon2017yolo9000,bochkovskiy2020yolov4,Jocher_YOLOv5_by_Ultralytics_2020,yolopose,Ge2021yolox,wang2023yolov7,yolov8,wang2024yolov9,wang2024yolov10,yolo11,tian2025yolov12,jocher2026ultralytics} and end-to-end detectors~\citep{zhao2024detrs,peng2025dfine,huang2025deim,liao2025rtdetrv4} based on DETR~\citep{carion2020detr} have steadily pushed the accuracy--latency frontier of real-time object detection. Within the DETR family, vision transformers (ViTs)~\citep{dosovitskiy2020image} have emerged as competitive backbones~\citep{chen2024lw,robinson2025rf,liu2026edgecrafter,huang2025deimv2}, benefiting from large pretrained models such as DINOv2~\citep{oquab2023dinov2}, DINOv3~\citep{simeoni2025dinov3}, and LingBot-Vision~\citep{lingbot-vision2026} through backbone initialization or knowledge distillation. ECDet~\citep{liu2026edgecrafter}, for instance, distills a large task-specialized teacher into a compact ViT and reaches strong overall accuracy. Yet overall accuracy can obscure a gap on small objects. Fig.~\ref{fig:aps} quantifies this difference across real-time DETRs on COCO. ViT-based detectors tend to achieve lower small-object AP (AP$_S$) than their CNN-based counterparts at comparable overall AP. The fitted trends reflect a systematic difference between the two architectures rather than individual model variations.

A key factor underlying this gap is the difference in feature hierarchies between CNNs and ViTs. 
CNNs naturally produce hierarchical representations at multiple resolutions, whereas ViTs typically generate a single-scale representation, often at a stride of 16. 
Multi-scale representations are essential for object detection, particularly for small objects, which rely on high-resolution features to preserve fine spatial details~\citep{liu2018path,lin2017feature}. To compensate for the lack of high-resolution representations, additional operations are often applied to ViT features, such as interpolation~\citep{liu2026edgecrafter} and deconvolution~\citep{li2022exploring}. 
However, these operations cannot fully replace features extracted natively at higher resolutions, which retain fine-grained spatial information directly from the input. A hierarchical backbone is the natural remedy, but the design of each stage is not free. Applying global self-attention at every stage yields substantial gains in both AP and AP$_S$, but more than doubles inference latency (Tab.~\ref{tab:variants}). Window attention, as adopted by Swin Transformer~\citep{liu2021swin}, reduces this overhead but yields lower detection accuracy under the distillation setting. These limitations call for a different balance between feature representation and computational efficiency.

In this paper, we introduce \textbf{H2-DETR}, a real-time detector built upon a hierarchical hybrid ViT that combines convolution and global self-attention at different stages. Convolutional blocks extract fine-grained features at high resolution, while global self-attention operates on coarser feature maps to capture image-wide context with lower computational cost. This design achieves better small-object detection than ECDet~\citep{liu2026edgecrafter} at comparable inference latency on COCO~\citep{lin2014microsoft}. The hierarchical structure also informs our knowledge distillation strategy. The plain ViT~\citep{dosovitskiy2020image} teacher encodes an image on a single spatial grid, whereas the student produces representations at multiple resolutions. Rather than aligning only one stage of the student with the teacher, we jointly align features from all student stages with the teacher's representation, enabling knowledge transfer across the entire feature hierarchy.

\ours{} advances the accuracy--latency trade-off for real-time object detection across different model scales. With Objects365~\citep{shao2019objects365} pretraining, \ours{}-S/M/L/X achieve $55.1/58.0/60.0/61.0$ box AP on COCO~\citep{lin2014microsoft}, respectively, outperforming their ECDet~\citep{liu2026edgecrafter} counterparts by $1.0$--$1.5$ AP at comparable inference latency (Fig.~\ref{fig:teaser}(a,b)). The gains are most pronounced on small objects, with improvements of $2.1$--$3.0$ points in AP$_S$ across all four scales. On VisDrone~\citep{zhu2021detection}, where small objects predominate, \ours{}-S and \ours{}-M improve overall AP over ECDet by $3.0$ and $3.6$ points, respectively (Fig.~\ref{fig:teaser}(d)). At higher accuracy levels, \ours{}-L comes within $0.1$ AP of RF-DETR-2X~\citep{robinson2025rf} at less than half its inference latency on an NVIDIA T4, while \ours{}-X surpasses RF-DETR-2X by $0.9$ AP with $41\%$ as many parameters and $1.68\times$ the inference speed (Fig.~\ref{fig:teaser}(c)). For instance segmentation, \ours{}-X achieves $51.1$ mask AP on COCO, making it, to the best of our knowledge, the first real-time instance segmentation model to exceed $50$ mask AP.

Our contributions are twofold:
\begin{itemize}
    \item We introduce \ours{}, a real-time detector that pairs a hierarchical hybrid ViT with multi-scale distillation. Early convolutions capture fine detail, later self-attention models global context, and a single-scale ViT teacher jointly supervises features from both.
    \item The proposed \ours{} achieves state-of-the-art performance in object detection and instance segmentation while offering a favorable trade-off among accuracy, parameters, and inference latency.
\end{itemize}

\section{Related Work}
\label{sec:rel}

\paragraph{Real-time object detection.} YOLOs~\citep{redmon2017yolo9000,bochkovskiy2020yolov4,Jocher_YOLOv5_by_Ultralytics_2020,yolopose,Ge2021yolox,wang2023yolov7,yolov8,wang2024yolov9,wang2024yolov10,yolo11,tian2025yolov12,jocher2026ultralytics} have consistently advanced the efficiency-accuracy trade-off through efficient CNN architectures and carefully designed detection pipelines. In parallel, DETR~\citep{carion2020detr} reformulates object detection as a set prediction problem, introducing an end-to-end paradigm that eliminates hand-crafted components such as anchor generation and non-maximum suppression. This paradigm has since attracted considerable research interest and achieved strong detection performance. Nevertheless, early DETR variants~\citep{zhu2021deformable,liu2022dab,li2022dn,zhang2023dino,zong2023detrs} often entail substantial computational costs, hindering their deployment in real-time scenarios. RT-DETR~\citep{zhao2024detrs} addresses this challenge with a hybrid encoder that efficiently processes multi-scale features, bringing end-to-end detection into the real-time regime and paving the way for further developments~\citep{peng2025dfine,huang2025deim}. Exploring ViTs as an alternative has recently gained increasing attention. LW-DETR~\citep{chen2024lw} adopts a self-supervised pretrained ViT as its backbone while removing the conventional detection encoder, demonstrating the potential of pretrained ViTs for efficient object detection. The applicability of ViTs has also expanded beyond object detection to instance segmentation and human pose estimation. RF-DETR~\citep{robinson2025rf} combines DINOv2~\citep{oquab2023dinov2} with neural architecture search to improve performance. EdgeCrafter~\citep{liu2026edgecrafter} enhances compact ViTs through task-specialized knowledge distillation, improving their representation capability for real-time dense prediction.

\begin{figure*}[t]
\centering
\includegraphics[width=\linewidth]{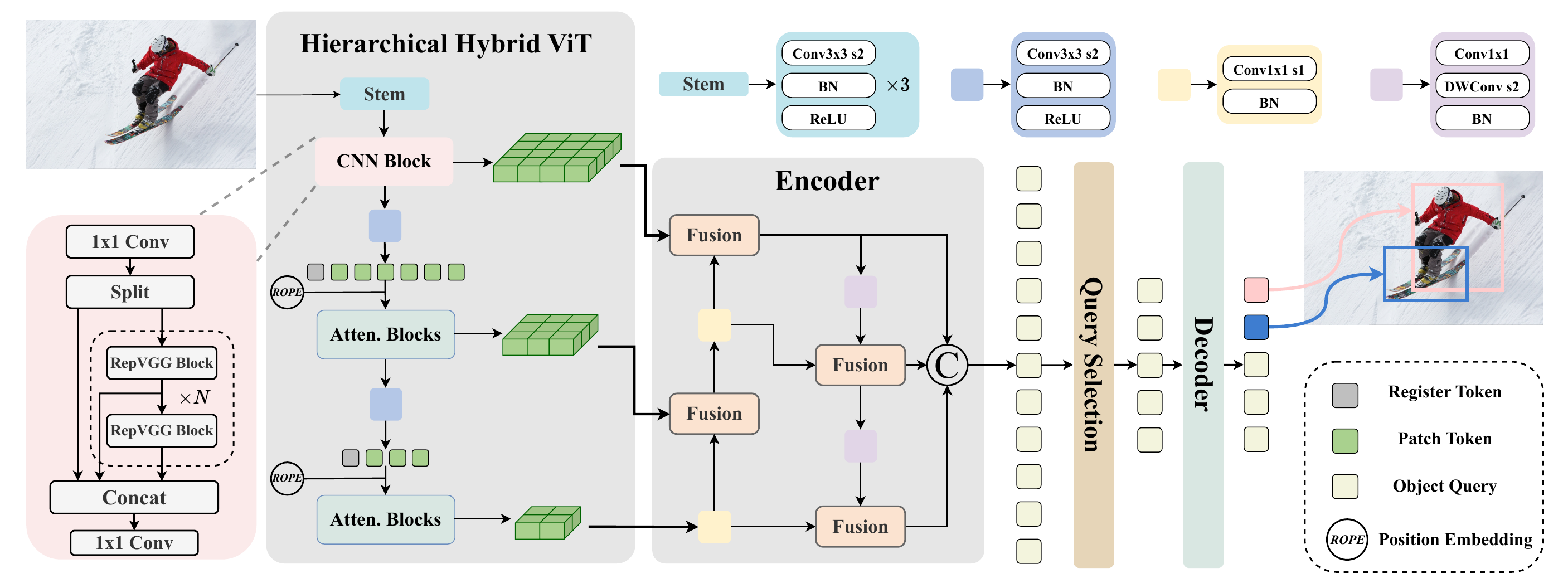}
  \caption{\textbf{Overview of \ours{}.} An input image is processed by a hierarchical hybrid ViT backbone to produce three feature maps at strides of 8, 16, and 32. The finest stage is convolutional, while the two deeper stages employ standard self-attention~\citep{dosovitskiy2020image}. The multi-scale features are then fused by a pure CNN-based PAN-style~\citep{liu2018path} encoder and fed into a task-specific decoder to generate predictions.}
  \label{fig:overview} 
\end{figure*}

\paragraph{Knowledge distillation in Object Detection.}
Knowledge distillation~\citep{hinton2015distilling} transfers knowledge from a high-capacity teacher to a compact student, providing an effective means of improving model performance under computational constraints. \citet{qi2021multi} address feature misalignment caused by different input resolutions by aligning multi-scale representations across resolutions. FGD~\citep{yang2022focal} distinguishes foreground regions from global context, using feature distillation and relation distillation to transfer object information and contextual knowledge to the student. More recently, RT-DETRv4~\citep{liao2025rtdetrv4} leverages DINOv3 for detector distillation, introducing a deep semantic injector to transfer high-level semantic representations and a gradient-guided adaptive modulation strategy to dynamically regulate the distillation strength. EdgeCrafter~\citep{liu2026edgecrafter} further explores distillation for compact ViTs by aligning the final student feature with the outputs of the teacher's last two transformer blocks through a linear adaptor.

\paragraph{Hybrid Architectures.}

Combining convolutions with ViTs has been widely explored~\citep{wu2021cvt,dai2021coatnet,graham2021levit,srinivas2021bottleneck,wang2022convolutional,pan2022edgevits,maaz2022edgenext,shaker2023swiftformer}. ~\citet{xiao2021early} showed that replacing the standard ViT patch embedding with stacked $3\times3$ convolutions can improve optimization stability and classification performance. CvT~\citep{wu2021cvt} replaces the token embedding and the query, key, and value projections with convolutions. CoAtNet~\citep{dai2021coatnet} unifies depthwise convolution and self-attention through relative attention, and LeViT~\citep{graham2021levit} uses a convolutional stem and substitutes an attention bias for positional encoding. However, most existing hybrid architectures are primarily designed for image classification, typically incorporating global attention into convolutional network or introducing convolutional operations to construct attention variants. In contrast, our backbone retains standard Transformer blocks with unmodified global self-attention, while integrating convolutional blocks at the highest-resolution stage to better capture fine-grained spatial details for object detection. Its architecture is carefully designed by considering the trade-offs among model capacity, parameter count, and inference latency.

\section{Method}
\label{sec:method}

Fig.~\ref{fig:overview} shows the overall architecture of \ours{}. A hierarchical hybrid backbone extracts multi-scale feature maps from the input image. Its early convolutional stage captures local details at high resolution, while the subsequent transformer stages model global context on progressively coarser grids. A convolutional encoder then fuses information across scales. Object queries are selected from the encoded features and iteratively refined by a decoder to produce the final predictions. We first describe the backbone architecture in Sec.~\ref{sec:backbone} and the detector's feature fusion mechanism. We then describe how multi-scale features from the backbone are distilled using a plain ViT teacher (Sec.~\ref{sec:distill}).

\subsection{Backbone Design}
\label{sec:backbone}

\begin{figure*}[htbp]
  \centering
    \includegraphics[width=\linewidth]{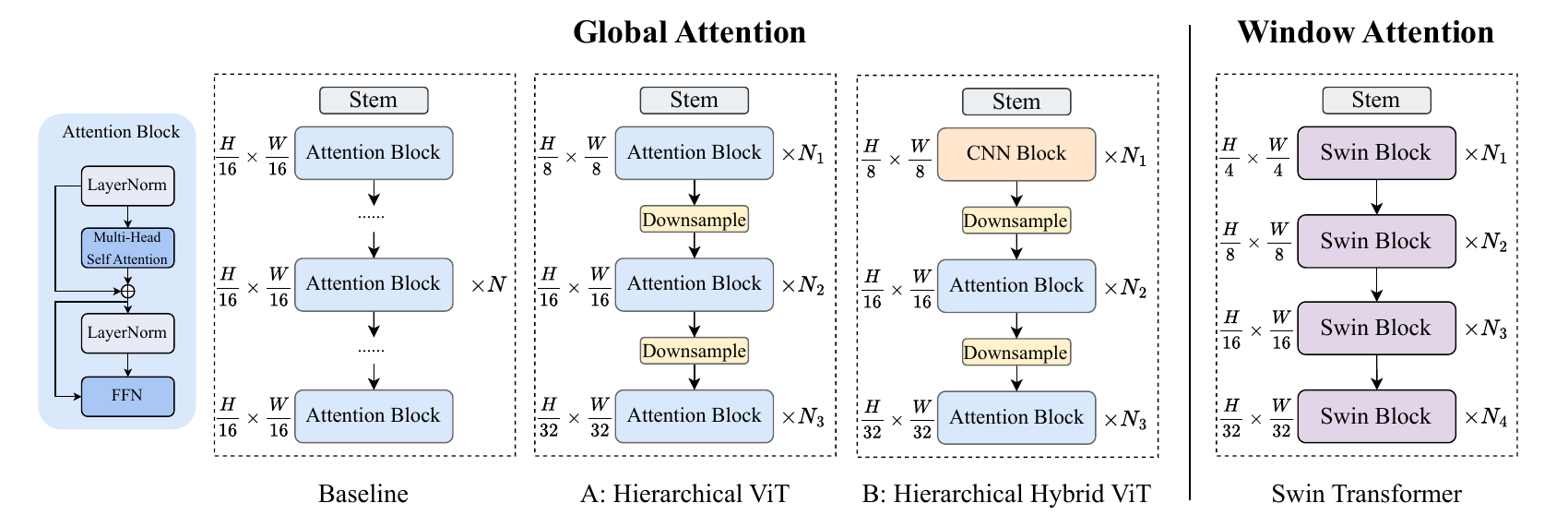}
\caption{\textbf{Hierarchical backbone variants.} The baseline is ECViT, introduced in ECDet~\citep{liu2026edgecrafter}. \textbf{A} is a hierarchical ViT with downsampling at designated stages. \textbf{B} is a hierarchical hybrid ViT that replaces self-attention with CNN blocks at the finest stage. We also include Swin Transformer~\citep{liu2021swin}, a representative hierarchical ViT that employs window attention.}
  \label{fig:variant}
\end{figure*}

Fig.~\ref{fig:variant} illustrates a series of hierarchical backbone variants derived from a plain ViT, with different choices of feature hierarchy and attention designs. Note that we provide an evaluation of all the designs using the same distillation and downstream training protocols and comparable parameter budgets (Tab.~\ref{tab:variants}).

\begin{itemize}
    \item \textbf{Single-scale ViT (Fig.~\ref{fig:variant} Baseline).} Our baseline is ECViT, the backbone of ECDet~\citep{liu2026edgecrafter}. A convolutional stem produces a stride-16 token grid, and all subsequent transformer blocks operate at this resolution. The detector obtains its feature pyramid by resampling and projecting the stride-16 representation. In particular, its finest detection features are produced by upsampling this map to stride 8.

    \item \textbf{Hierarchical ViT with global attention (Fig.~\ref{fig:variant} A).} We organize the backbone into three stages with progressive downsampling and retain global self-attention in every stage. This design computes the finest features directly at stride 8. It also applies global attention to the largest token grid, where the cost of comparing all token pairs is highest.

    \item \textbf{Our hierarchical hybrid ViT (Fig.~\ref{fig:variant} B).} We retain the three-stage hierarchy and replace global attention in the finest stage with convolution. This lets the backbone extract local features before further downsampling and reserve global attention for the two coarser stages. As shown in Tab.~\ref{tab:variants}, this choice retains much of the small-object gain of the fully attentional hierarchy at a latency comparable to ECViT.

    \item \textbf{Hierarchical ViT with window attention (Fig.~\ref{fig:variant} Swin).} As an alternative way to limit attention cost, we evaluate a Swin backbone~\citep{liu2021swin}. It computes attention within local windows and exchanges information across windows through shifted partitions. We scale the backbone to a parameter budget comparable to the other variants.
\end{itemize}

\paragraph{Implementation of the hybrid backbone.} 
For an input of size $H \times W$, three successive $3 \times 3$ stride-2 convolutions form the stem. A C2f-style module~\citep{yolov8} with stacked RepVGG blocks~\citep{ding2021repvgg} processes the resulting stride-8 grid to produce $F_1$. Each deeper stage begins with a stride-2 convolution, followed by transformer blocks with global self-attention. Following ECViT, we append one register token to the spatial tokens in each attention stage~\citep{darcet2024vision,liu2026edgecrafter}. The spatial outputs form $F_2$ and $F_3$. The three features passed to the encoder are thus $F_i \in \mathbb{R}^{(H/s_i) \times (W/s_i) \times C_i}$, where $(s_1,s_2,s_3)=(8,16,32)$ and $C_i$ is the channel width of stage $i$.

\subsection{Feature Fusion and Prediction}

The backbone supplies three native feature scales and already models global context in its deeper stages. We therefore use a convolutional PAN-style encoder~\citep{liu2018path} to fuse the feature maps. After projecting them to a common channel width, a top-down path upsamples coarser features and adds them to finer features. A bottom-up path then carries the fused fine-scale information back to the coarser levels. The detector selects object queries from the encoded features, and the decoder iteratively refines their predictions. For instance segmentation, we reuse the detection backbone with a task-specific decoder.

\begin{figure}[t]
  \centering
  \includegraphics[width=\linewidth]{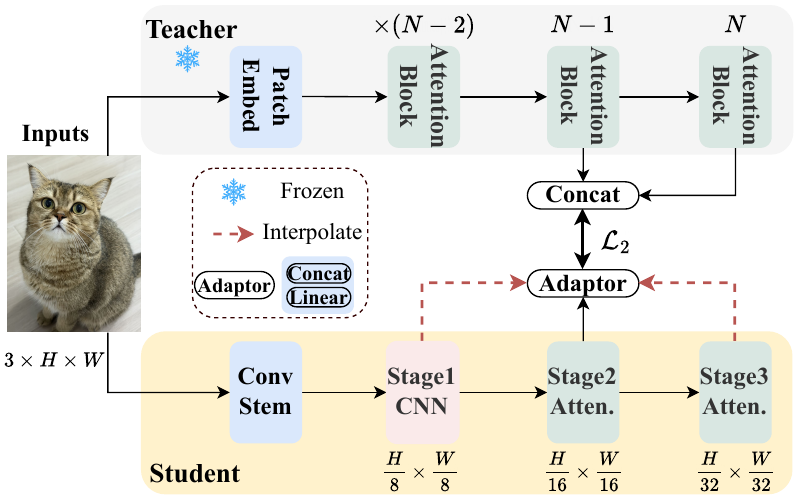}

\caption{\textbf{Backbone distillation.} The frozen teacher concatenates the outputs of its last two Transformer blocks, while the student's three feature maps are interpolated to the teacher's spatial resolution and concatenated. A two-layer adaptor aligns the features using a squared $\ell_2$ loss.}
   \label{fig:distill}
\end{figure}

\subsection{Multi-scale Feature Distillation}
\label{sec:distill}

Fig.~\ref{fig:distill} illustrates our multi-scale distillation strategy. We retain the task-specialized teacher from EdgeCrafter~\citep{liu2026edgecrafter} and extend feature matching to all three stages of the hierarchical student. Their features are aligned to the teacher's spatial grid and matched jointly to a single target.

\paragraph{Teacher representation.}
Following EdgeCrafter~\citep{liu2026edgecrafter}, we distill the student backbone on ImageNet-1K~\citep{deng2009imagenet} and COCO~\citep{lin2014microsoft} before downstream training. The teacher is the frozen backbone of a detector trained with DINOv3~\citep{simeoni2025dinov3}. Let $T^{(\ell)}$ denote the spatial feature map from teacher block $\ell$, with blocks numbered from 1 to $L$. The final two blocks share a stride-16 grid, so we concatenate their outputs along the channel dimension to form a single target,
\begin{equation}
    T = \operatorname{Concat}\bigl(T^{(L-1)}, T^{(L)}\bigr).
\end{equation}

\paragraph{Joint student alignment.}
The student features describe the same image at three resolutions. To compare them with $T$, we resize $F_1$ and $F_3$ to the teacher grid and retain $F_2$ at its native stride of 16. We concatenate the aligned features along the channel dimension and project them into the teacher's feature space with a two-layer linear adaptor $A$. Writing $\mathcal{R}$ for interpolation to the teacher grid, the student representation and distillation loss are
\begin{gather}
    \widetilde{F} = \operatorname{Concat}\bigl(\mathcal{R}(F_1), F_2, \mathcal{R}(F_3)\bigr),\\
    \mathcal{L}_{\mathrm{dist}} = \bigl\|A(\widetilde{F}) - T\bigr\|_2^2.
\end{gather}
A single feature-matching loss thus supervises all three stages. The resizing and adaptor are used only for distillation. At inference, the encoder receives the original feature maps $F_1$, $F_2$, and $F_3$. Further details of the distillation are provided in the Appendix.

\section{Experiments}
\label{sec:exp}

\begin{table}[t]
\caption{Results on the \texttt{val} split of VisDrone2019-DET~\citep{zhu2021detection}.
All models use an input resolution of $640 \times 640$.
$^{\dagger}$ denotes results reproduced by us.}
	\label{tab:visdrone}
	\begin{center}

			\begin{tabular}{l | c  | c c}
            \toprule
				Model 
				& \#Params. 
				& AP
				& AP$_{50}$ \\
            \midrule
             \hline
            ECDet-S$^{\dagger}$~\citep{liu2026edgecrafter} & 9.8 M  & 27.0 & 46.4  \\
            \ours{}-S & 9.9 M  & \textbf{30.0} & \textbf{50.2} \\

            \hline
            FBRT-YOLO~\citep{xiao2025fbrt}  %
            & 22.8 M   & 30.1 & 48.4  \\ 
            ECDet-M$^{\dagger}$~\citep{liu2026edgecrafter} & 19.2 M  & 28.7 & 48.7  \\ 
            
            \ours{}-M & 19.5 M  & \textbf{32.3} & \textbf{53.4}  \\
            \bottomrule

    \end{tabular}

    \end{center}

\end{table}

We evaluate on COCO~\citep{lin2014microsoft} for object detection and instance segmentation, and on VisDrone2019-DET~\citep{zhu2021detection} for aerial object detection. We use the \texttt{val2017} split of COCO and the \texttt{val} split of VisDrone2019-DET for evaluation. For COCO, we report box AP, AP$_{50}$, AP$_{75}$, and AP for small, medium, and large objects, as well as mask AP for instance segmentation. For VisDrone, we report only AP and AP$_{50}$. All \ours{} variants use an input resolution of $640 \times 640$. Latency is measured on an NVIDIA T4 GPU using TensorRT 10.6, FP16 precision, and batch size 1. Further experimental details, full evaluation results, and comparisons with existing methods are provided in the Appendix.

\begin{table*}[!ht]
	\caption{\textbf{Performance comparison of real-time object detectors on COCO~\citep{lin2014microsoft} \texttt{val2017}.}
Latency is measured on an NVIDIA T4 GPU with batch size 1 under FP16 using TensorRT (v10.6), following RT-DETR~\citep{zhao2024detrs} and D-FINE~\citep{peng2025dfine}. $^{*}$ denotes pre-training on Objects365~\citep{shao2019objects365}.}
	\label{tab:cocodetection}
	\begin{center}
		\begin{adjustbox}{width=0.99\textwidth}
			\begin{tabular}{l | crcc | ccc ccc}
				\toprule
				\hline
				Model & \#Epochs & \#Params. & GFLOPs & Latency (ms) & AP$^{val}$ & AP$^{val}_{50}$ & AP$^{val}_{75}$ & AP$^{val}_S$ & AP$^{val}_M$ & AP$^{val}_L$ \\
				\midrule
				\hline
				RT-DETRv4-S~\citep{liao2025rtdetrv4} & 132 & 10M & 25 &  3.60 & 49.7 & 66.8 & 54.1 & 30.2 & 53.6 & 66.9 \\

                LW-DETR-S$^{*}$~\citep{chen2024lw} & 60 & 15M & 32 & 3.09  & 48.0 & 66.9 & 51.7 & 26.8 & 52.5 & 65.5 \\
				D-FINE-S$^{*}$~\citep{peng2025dfine} & - & 10M & 25 & 3.60 & 50.7 & 67.6 & 55.1 & 32.7 & 54.6 & 66.5 \\
				RF-DETR-S$^{*}$~\citep{robinson2025rf} & - & 32M & 60 & 3.65  & 52.9 & 71.9 & 57.0 & 32.0 & 58.3 & 73.0 \\
				YOLO26-S$^{*}$~\citep{jocher2026ultralytics} & 70 & 10M & 21 & 2.59 & 47.8 & 64.6 & 52.1 & 29.1 & 52.5 & 64.3  \\
                ECDet-S$^{*}$~\citep{liu2026edgecrafter} & 30 & 10M & 50 & 5.41 & 53.6 & 71.0 & 58.0 & 35.1 & 58.3 & 71.8  \\
				\rowcolor{blue!10}  \textbf{\ours{}-S} & 74 & 10M & 55 & 5.20 & \textbf{53.1} & \textbf{70.6} & \textbf{57.6} & \textbf{35.3} & \textbf{57.5} & \textbf{71.3} \\
                \rowcolor{blue!10}  \textbf{\ours{}-S$^{*}$} & 30 & 10M & 55 & 5.20 & \textbf{55.1} & \textbf{72.6} & \textbf{59.9} & \textbf{37.7} & \textbf{59.5} & \textbf{72.0} \\

				\midrule
				RT-DETRv4-M~\citep{liao2025rtdetrv4} &  102& 19M & 57 & 5.66  & 53.5 & 71.1 & 58.1 & 34.9 & 57.7 & 72.1 \\
                
				LW-DETR-M$^{*}$~\citep{chen2024lw} & 60 & 28M & 84 & 5.27  & 52.6 & 72.0 & 56.7 & 32.6 & 57.7 & 70.7 \\
				D-FINE-M$^{*}$~\citep{peng2025dfine} & - & 19M & 57 & 5.66  & 55.1 & 72.6 & 59.7 & 37.9 & 59.4 & 71.7 \\
				 RF-DETR-M$^{*}$~\citep{robinson2025rf} & - & 34M & 79 & 4.62  & 54.7 & 73.5 & 59.2 & 36.1 & 59.7 & 73.8 \\
				YOLO26-M$^{*}$~\citep{jocher2026ultralytics} & 80 & 20M & 68 & 4.54 & 52.5 & 69.8 & 57.2 & 36.2 & 56.9 & 68.5 \\
               ECDet-M$^{*}$~\citep{liu2026edgecrafter} & 30 & 19M & 85 & 7.98 & 56.7 & 74.3 & 61.8 & 38.9 & 61.5 & 74.0 \\

				\rowcolor{blue!10} \textbf{{\ours{}}-M} & 62 & 20M & 99 & 7.71 & \textbf{56.0} & \textbf{73.7} & \textbf{60.7} & \textbf{38.6} & \textbf{60.3} & \textbf{73.6} \\
                \rowcolor{blue!10} \textbf{{\ours{}}-M$^{*}$} & 30 & 20M & 99 & 7.71 & \textbf{58.0} & \textbf{75.3} & \textbf{63.4} & \textbf{41.6} & \textbf{62.1} & \textbf{74.6} \\

				\midrule
				RT-DETRv4-L~\citep{liao2025rtdetrv4}& 58 & 31M & 91 & 8.10 & 55.4 & 73.0 & 60.3  & 37.1 & 60.1 & 72.9 \\
                
				LW-DETR-L$^{*}$~\citep{chen2024lw} & 60 & 47M & 138 & 8.25  & 56.1 & 74.6 & 60.9 & 37.2 & 60.4 & 73.0 \\
				D-FINE-L$^{*}$~\citep{peng2025dfine} & - & 31M & 91 & 8.10 & 57.1 & 74.7 & 62.0 & 40.0 & 61.5 & 74.2 \\
				RF-DETR-L$^{*}$~\citep{robinson2025rf} & - & 34M & 126 & 7.38  & 56.5 & 75.1 & 61.3 & 39.0 & 61.0 & 73.9 \\
				YOLO26-L$^{*}$~\citep{jocher2026ultralytics} & 60 & 25M & 87 & 6.20 & 54.3 & 71.5 & 59.4 & 37.8 & 58.6 & 70.3 \\
                ECDet-L$^{*}$~\citep{liu2026edgecrafter} & 30 & 33M & 147 & 10.49 & 59.0 & 76.9 & 64.3 & 42.0 & 64.1 & 76.1 \\

				\rowcolor{blue!10} \textbf{\ours{}-L} & 50 & 33M & 152 & 10.28 & \textbf{57.9} & \textbf{75.7} & \textbf{63.0} & \textbf{41.1} & \textbf{62.7} & \textbf{74.8} \\
                \rowcolor{blue!10} \textbf{\ours{}-L$^{*}$} & 30 & 33M & 152 & 10.28 & \textbf{60.0} & \textbf{77.4} & \textbf{65.7} & \textbf{44.1} & \textbf{64.8} & \textbf{76.4} \\

				\midrule
				RT-DETRv4-X~\citep{liao2025rtdetrv4} & 58 & 62M & 202 & 12.90  & 57.0 & 74.6 & 62.1 & 39.5 & 61.9 & 74.8 \\

				LW-DETR-X$^{*}$~\citep{chen2024lw} & 60 & 118M & 343 & 16.06  & 58.3 & 76.9 & 63.3 & 40.9 & 63.3 & 74.8 \\
				D-FINE-X$^{*}$~\citep{peng2025dfine} & - & 62M & 202 & 12.90 & 59.3 & 76.8 & 64.6 & 42.3 & 64.2 & 76.4 \\
				RF-DETR-X$^{*}$~\citep{robinson2025rf} & - & 126M & 299 & 14.79  & 58.6 & 77.4 & 63.8 & 40.3 & 63.9 & 76.2 \\
                RF-DETR-2X$^{*}$~\citep{robinson2025rf} & - & 127M & 438 & 23.37  & 60.1 & 78.5 & 65.5 & 43.2 & 64.9 & 76.2 \\
				YOLO26-X$^{*}$~\citep{jocher2026ultralytics}  & 40 & 56M & 194& 11.65 & 56.9 & 74.1 & 62.1 & 41.3 & 61.2 & 72.7 \\
            ECDet-X$^{*}$~\citep{liu2026edgecrafter}& 30 & 49M & 204 & 12.70 & 59.9 & 77.5 & 65.2 & 42.4 & 64.8 & 77.0  \\

				\rowcolor{blue!10} \textbf{\ours{}-X} & 50 & 52M & 261 &  13.91& \textbf{59.0} & \textbf{76.7} &  \textbf{64.4} &  \textbf{42.8} & \textbf{63.9} & \textbf{75.6}  \\
                \rowcolor{blue!10} \textbf{\ours{}-X$^{*}$} & 30 & 52M & 261 &  13.91& \textbf{61.0} & \textbf{78.4} & \textbf{66.6} & \textbf{45.4} & \textbf{65.6} & \textbf{77.0}  \\
				\bottomrule
			\end{tabular}
		\end{adjustbox}
	\end{center}
\end{table*}

\begin{table*}[t]
	\caption{\textbf{Performance comparison of real-time instance segmentation models on COCO~\citep{lin2014microsoft} \texttt{val2017}.} 
		 The \textbf{Extra Sup.} column reports additional task annotations beyond COCO. \texttt{O365} denotes Objects365 detection pretraining~\citep{shao2019objects365} without pseudo masks; \texttt{O365+SAM2} additionally uses SAM2~\citep{ravi2025sam} pseudo-instance masks.} 
	\label{tab:seg_res}
	\begin{center}
		\begin{adjustbox}{width= \textwidth}
			\begin{tabular}{l c | rcc |c ccc cc}
				\toprule
				\hline
				Model 
				& Extra Sup.
				& \#Params. 
				& GFLOPs 
				& Latency (ms) 
				& AP$^{val}$ 
				& AP$^{val}_{50}$ 
				& AP$^{val}_{75}$ 
				& AP$^{val}_S$ 
				& AP$^{val}_M$ 
				& AP$^{val}_L$ \\
				\midrule
				\hline
				YOLO26-Seg-S~\citep{jocher2026ultralytics} & O365+SAM2 & 10.4M  & 34.2 & 3.51 & 40.0 & 61.5 & 43.0 & 21.0 & 44.5 & 57.3 \\
				RF-DETR-Seg-S~\citep{robinson2025rf} & O365+SAM2 & 33.7M  & 70.6 & 4.81  & 43.1 & 66.2 & 45.9 & 21.9 & 48.5 & 64.1 \\
                ECInSeg-S~\cite{liu2026edgecrafter} & O365 & 10.3M & 57.0 & 6.96 & 43.9 & 66.7 & 46.9 & 21.6 & 47.1 & 66.7 \\
                
                \rowcolor{blue!10}\textbf{\ours{}-S} & \textbf{--} & 9.8M & 63.6  & 6.93 & \textbf{44.4} & \textbf{66.6} & \textbf{47.7} & \textbf{22.7} & \textbf{47.4} & \textbf{66.0} \\
                \rowcolor{blue!10}\textbf{\ours{}-S} & O365 & 9.8M & 63.6  & 6.93 & \textbf{45.8} & \textbf{68.2} & \textbf{49.5} & \textbf{24.8} & \textbf{49.3} & \textbf{66.5} \\

				\hline
				YOLO26-Seg-M~\citep{jocher2026ultralytics} & O365+SAM2 & 23.6M  & 121.5 & 6.53  & 44.1& 66.8 & 47.7 & 25.6 & 48.9 & 60.2 \\
				 RF-DETR-Seg-M~\citep{robinson2025rf} & O365+SAM2 & 35.7M  & 102.0 & 6.35 & 45.3 & 68.4 & 48.8 & 25.5 & 50.4 & 65.3 \\
                
                ECInSeg-M~\cite{liu2026edgecrafter} & O365 & 20.1M & 96.1  & 9.85 & 46.9 & 70.2 & 50.5 & 25.2 & 50.7 & 69.0 \\
				\rowcolor{blue!10} \textbf{\ours{}-M} & \textbf{--} & 19.1M & 112.9 & 9.79 & \textbf{46.9} & \textbf{69.8} & \textbf{50.8} & \textbf{25.0} & \textbf{50.2} & \textbf{68.7} \\
                \rowcolor{blue!10} \textbf{\ours{}-M} & O365 & 19.1M & 112.9 & 9.79 & \textbf{48.2} & \textbf{71.1} & \textbf{52.4} & \textbf{27.3} & \textbf{51.4} & \textbf{69.8} \\

				\hline
				YOLO26-Seg-L~\citep{jocher2026ultralytics} & O365+SAM2 & 28.0M  & 139.8 & 7.77  & 45.5 & 68.7 & 49.2 & 27.1 & 50.4 & 62.8     \\        
				RF-DETR-Seg-L~\citep{robinson2025rf} & O365+SAM2 & 36.2M  & 151.1 & 9.42  & 47.1 & 70.5 & 50.9 & 28.4 & 52.1 & 65.6 \\   

                ECInSeg-L~\cite{liu2026edgecrafter}  & O365 & 33.6M & 158.3 & 12.56 & 48.8 & 72.9 & 53.0 & 27.4 & 52.8 & 71.0 \\
                
				 \rowcolor{blue!10}\textbf{\ours{}-L}   & \textbf{--} & 32.5M & 165.8 & 12.41 & \textbf{48.8} & \textbf{72.2} & \textbf{53.1} & \textbf{27.3} & \textbf{52.6} & \textbf{70.2} \\
             \rowcolor{blue!10}\textbf{\ours{}-L}   & O365 & 32.5M & 165.8 & 12.41 & \textbf{50.2} & \textbf{73.5} & \textbf{54.7} & \textbf{29.4} & \textbf{54.1} & \textbf{71.2} \\

				\hline
				MaskDINO~\citep{li2023maskdino} & -- & 52.1M & 286 & -  & 46.3 & 69.0 & 50.7 & 26.1 & 49.3 & 66.1 \\
				YOLO26-Seg-X~\citep{jocher2026ultralytics} & O365+SAM2 & 62.8M  & 313.5 & 15.13  & 47.0 & 70.8 & 51.1 & 29.7 & 51.8 & 63.1 \\
				RF-DETR-Seg-X~\citep{robinson2025rf} & O365+SAM2 & 38.1M  & 260.0 & 15.42 & 48.8 & 72.2 & 53.1 & 30.6 & 53.3 & 65.9 \\ 
                RF-DETR-Seg-2X~\citep{robinson2025rf} & O365+SAM2 & 38.6M  & 435.3 & 25.75 & 49.9 & 73.1 & 54.5 & 33.9 & 54.1 & 65.7 \\

                ECInSeg-X~\cite{liu2026edgecrafter}  & O365 & 49.9M & 215.6 & 14.96 & 49.8 & 73.7 & 53.8 & 27.6 & 53.9 & 71.9 \\
				 \rowcolor{blue!10}\textbf{\ours{}-X}  & \textbf{--} & 51.1M & 274.2 & 15.50 & \textbf{50.1} & \textbf{73.8} & \textbf{54.5} & \textbf{29.3} & \textbf{54.1} & \textbf{71.1} \\
				 \rowcolor{blue!10}\textbf{\ours{}-X}  & O365 & 51.1M & 274.2 & 15.50 & \textbf{51.1} & \textbf{74.8} & \textbf{55.8} & \textbf{31.3} & \textbf{55.0} & \textbf{71.7} \\

				\bottomrule
			\end{tabular}
		\end{adjustbox}
	\end{center}
\end{table*}

\subsection{Object Detection}
\paragraph{Validation on VisDrone~\citep{zhu2021detection}.} 
We evaluate \ours{} on VisDrone2019-DET~\citep{zhu2021detection}, a benchmark for object detection in drone-captured images. It features diverse scenes, substantial scale variation, crowded objects, and frequent occlusions, posing challenges for aerial object detection. As shown in Tab.~\ref{tab:visdrone}, \ours{}-S improves overall box AP from $27.0$ to $30.0$ over our reproduced ECDet-S~\citep{liu2026edgecrafter} baseline. The gain persists at the medium scale, where \ours{}-M reaches $32.3$ AP compared with $28.7$ for ECDet-M. Both variants therefore gain above three AP points with nearly the same parameter counts as their respective baselines. \ours{}-M also outperforms FBRT-YOLO~\citep{xiao2025fbrt}, a detector designed specifically for aerial imagery.

\paragraph{Comparison with state-of-the-art detectors on COCO~\citep{lin2014microsoft}.} Tab.~\ref{tab:cocodetection} compares \ours{} with recent real-time detectors on COCO. Without Objects365 pretraining, \ours{}-M and \ours{}-L outperform RT-DETRv4-L and RT-DETRv4-X~\citep{liao2025rtdetrv4}, respectively, with fewer parameters and lower inference latency. With Objects365 pretraining~\citep{shao2019objects365}, \ours{} improves overall AP over ECDet~\citep{liu2026edgecrafter} at all four model scales, with consistently larger gains on small objects ($2.1$--$3.0$ points in AP$_S$). Since model tiers differ across detector families, we also compare latency at similar accuracy (Fig.~\ref{fig:teaser}). At $55.1$ AP, \ours{}-S matches D-FINE-M~\citep{peng2025dfine} with lower latency and roughly half as many parameters. At higher
accuracy levels, to the best of our knowledge, \ours{} and RF-DETR~\citep{robinson2025rf} are the only real-time detector families reported to reach $60$ AP on COCO. \ours{}-L obtains $60.0$ AP, within $0.1$ AP of RF-DETR-2X, while using $3.85\times$ fewer parameters ($33$M vs.\ $127$M) and running $2.27\times$ faster ($10.28$\,ms vs.\ $23.37$\,ms). \ours{}-X increases AP to $61.0$, exceeding RF-DETR-2X by $0.9$ AP with $2.44\times$ fewer parameters ($52$M vs.\ $127$M) and running $1.68\times$ faster ($13.91$\,ms vs.\ $23.37$\,ms).

\subsection{Instance Segmentation}
We adapt \ours{} to instance segmentation by reusing the backbone of detector and pairing it with a task-specific decoder that predicts a mask for each object instance. We train the segmentation model using COCO mask annotations, without the additional SAM~2 pseudo-masks~\citep{ravi2025sam} used by RF-DETR-Seg~\citep{robinson2025rf} and YOLO26-Seg~\citep{jocher2026ultralytics}.

As shown in Tab.~\ref{tab:seg_res}, \ours{} outperforms the corresponding ECInSeg~\citep{liu2026edgecrafter} models at every scale with comparable inference latency. Both \ours{}-L and \ours{}-X surpass $50$ mask AP. Notably, \ours{} is the first real-time instance segmentation model to surpass $50$ mask AP on COCO. Compared with the strongest competing model, RF-DETR-Seg-2X, \ours{}-X achieves higher mask AP ($51.1$ vs.\ $49.9$) while running $1.66\times$ faster ($15.50$ vs.\ $25.75$\,ms).

\subsection{Ablation Study and Analysis}

\paragraph{Ablation Study on Hybrid Backbone.}
\begin{table}[t]
\caption{\textbf{Results of backbone variants on COCO~\citep{lin2014microsoft} \texttt{val2017}}. Variant A is based on a hierarchical ViT, Variant B on a hierarchical hybrid ViT, and Swin denotes the Swin Transformer~\citep{liu2021swin}. All variants follow the same distillation pipeline and training configuration as ECDet-M~\citep{liu2026edgecrafter}. Latency is measured on an NVIDIA T4 GPU with batch size 1 using FP16 precision and TensorRT.}

\label{tab:variants}
\centering
\begin{adjustbox}{width=0.47\textwidth}
\begin{tabu}{c c c c c}
\toprule
Variant & \#Params. & AP$^{val}$ & AP$_{S}$ & Latency (ms) \\
\midrule
\rowfont{\color{gray}} baseline  & 19.2 M  & 54.3 & 35.9 & 7.98  \\
Swin & 20.1 M  & 52.3 \down{2.0} & 35.3 \down{0.6} & 7.57 \\
A & 20.5 M  & 56.8 \up{2.5}   & 39.9 \up{4.0}   & 18.70 \\
B (Ours) & 20.0 M  & 55.9 \up{1.6}   & 38.4 \up{2.5}   & 7.79 \\
\bottomrule
\end{tabu}
\end{adjustbox}
\end{table}

Tab.~\ref{tab:variants} investigates the effects of different backbone designs under the same distillation pipeline and training configuration. Compared with the baseline, Variant A introduces a hierarchical structure while retaining global self-attention at every stage. It improves AP by $2.5$ points and AP$_S$ by $4.0$ points, demonstrating the benefit of multi-scale representations, particularly for small-object detection. However, applying global self-attention to high-resolution feature maps incurs substantial computational overhead, increasing latency from $7.98$ to $18.70$ ms. Variant B addresses this efficiency issue by replacing global self-attention at the finest stage with convolution, while retaining global self-attention at coarser stages. This hybrid design achieves $55.9$ AP and $38.4$ AP$_S$, improving over the baseline by $1.6$ and $2.5$ points, respectively, at comparable latency. The results show that convolution at the finest stage can effectively capture high-resolution spatial details, while global self-attention at coarser stages provides efficient context modeling. This combination offers a favorable balance between detection accuracy and inference efficiency. We also evaluate Swin as an alternative hierarchical backbone. Despite its hierarchical structure, Swin achieves $52.3$ AP, below the baseline. This result suggests that the choice of attention mechanism also matters when transferring knowledge from a plain ViT teacher. In particular, the architectural differences introduced by window attention may make feature-based distillation less effective~\citep{passalis2020heterogeneous,li2025fuse,hao2023one}.

\paragraph{Multi-stage feature distillation.}

Tab.~\ref{tab:distill_stages} investigates the contribution of multi-stage feature distillation by progressively incorporating student features from different stages into the distillation objective. Distillation with the deepest-stage feature ($S_3$) achieves $55.4$ AP. Adding the intermediate-stage feature ($S_2$) further increases AP to $55.6$, with consistent gains in AP$_M$ and AP$_L$. Incorporating the highest-resolution feature ($S_1$) brings a more substantial improvement, raising AP to $56.0$ and AP$_S$ to $38.6$. Compared with distillation from $S_3$ alone, jointly aligning features from all three stages yields gains of $0.6$ AP and $1.1$ AP$_S$. Furthermore, our architecture maintains compatibility with the teacher, yielding a $4.9$ AP gain over the non-distilled baseline.

\begin{table}[t]
\caption{\textbf{Ablation of multi-stage feature distillation.}
We progressively incorporate the three student stages into the distillation
objective. $S_1$, $S_2$, and $S_3$ denote feature maps at strides 8, 16, and 32,
respectively.}
\label{tab:distill_stages}
\centering
\begin{adjustbox}{width=0.8\linewidth}
\begin{tabular}{c c c | c c c c}
\toprule
$S_1$ & $S_2$ & $S_3$
& AP$^{val}$ & AP$_S$ & AP$_M$ & AP$_L$ \\
\midrule
& & &\color{gray}51.1 &  \color{gray}34.1     & \color{gray}54.6 &  \color{gray}66.3   
\\
      &       & \checkmark & 55.4 & 37.5 & 59.6  & 72.9 \\
      & \checkmark & \checkmark & 55.6 & 37.5 & 59.8  & 73.1 \\
\checkmark & \checkmark & \checkmark
& \textbf{56.0} & \textbf{38.6} & \textbf{60.3} & \textbf{73.6} \\
\bottomrule
\end{tabular}
\end{adjustbox}
\end{table}

\paragraph{Downsampling operator.}
Tab.~\ref{tab:downsample} compares stride-2 convolution and bilinear interpolation for reducing the spatial resolution between consecutive backbone stages. Although interpolation slightly reduces the parameter count and latency, it leads to a noticeable performance drop of $0.8$ AP. In contrast, stride-2 convolution achieves $56.0$ AP, offering a more favorable trade-off between accuracy, parameter count, and latency. We therefore adopt stride-2 convolution as the default downsampling operator in \ours{}.

\begin{table}[!t]
\caption{\textbf{Ablation of the downsampling operator between backbone stages.}
Both variants keep the \ours{}-M configuration and differ only in the operator
that halves the spatial resolution.
a stride-2 convolution (Conv) or bilinear interpolation.}
\label{tab:downsample}
\centering
\begin{adjustbox}{width=0.47\textwidth}
\begin{tabular}{l c c c }
\toprule
Downsampling & \#Params. & AP$^{val}$  & Latency (ms) \\
\midrule
Conv & 19.5 M  & 56.0  & 7.71 \\
Interpolation & 18.3 M  & 55.2  & 7.53 \\
\bottomrule
\end{tabular}
\end{adjustbox}
\end{table}

\begin{figure}[!t]
  \centering
    \includegraphics[width=\linewidth]{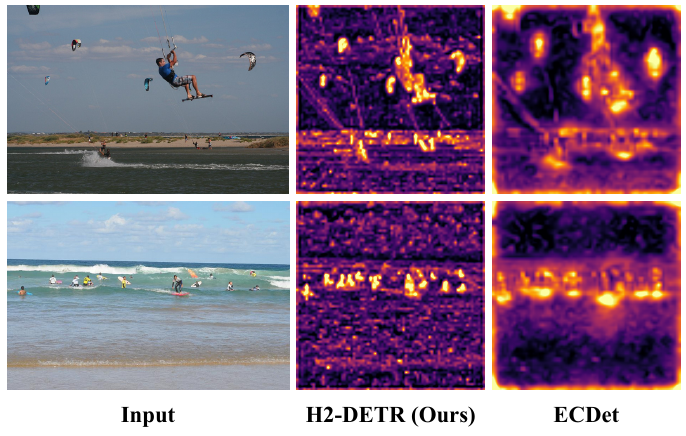}
\caption{\textbf{Comparison of finest features.} Visualization of the finest (stride-8) feature maps from H2-DETR-M and ECDet-M. \ours{} uses native representations, whereas ECDet relies on interpolation and a projection layer.}
  \label{fig:featuremap}
\end{figure}

\paragraph{Feature visualization.}
Fig.~\ref{fig:featuremap} compares the stride-8 feature maps produced by \ours{}-M and ECDet-M for the same input. \ours{} produces more localized and sharper responses around small objects, while ECDet exhibits more diffuse activations and fails to preserve responses to many of these objects. More visualizations are provided in the Appendix.

\section{Conclusion}
\label{sec:con}

We present \ours{}, a real-time object detector built upon a hierarchical hybrid ViT. By combining convolution at the finest-resolution stage with global self-attention at coarser stages, \ours{} captures fine-grained spatial details and global context while naturally producing multi-scale representations. We further introduced a multi-stage feature distillation strategy that jointly aligns hierarchical features with a task-specialized teacher. Extensive experiments on COCO and VisDrone demonstrate the effectiveness of our approach in improving small-object detection while establishing a new state of the art in real-time object detection.

\section*{Acknowledgments}

We would like to express our gratitude to the technical staff at Intellindust for their support, as well as to Caizhi Zhu and Xiao Zhou for their valuable assistance.

{
    \small
    \bibliographystyle{ieeenat_fullname}
    \bibliography{main}
}

\setcounter{table}{0}
\setcounter{figure}{0}
\setcounter{equation}{0}

\renewcommand{\thetable}{S\arabic{table}}
\renewcommand{\thefigure}{S\arabic{figure}}
\renewcommand{\theequation}{S\arabic{equation}}
\appendix
\setcounter{section}{0}
\clearpage
\setcounter{page}{1}
\maketitlesupplementary

\section{Model Configurations}

Table~\ref{tab:config} reports the backbone, encoder, and decoder configurations
of the four \ours{} variants. All variants use $640\times640$ inputs and produce
hierarchical features at strides 8, 16, and 32. The backbone consists of a
C2f-style module~\citep{yolov8} comprising stacked RepVGG
blocks~\citep{ding2021repvgg} at the highest-resolution stage, followed by
global self-attention~\citep{dosovitskiy2020image} at the two coarser stages.
Model width and depth are scaled across variants, and the corresponding
channel dimensions, numbers of attention heads, and FFN expansion ratios are
listed in the table.

\begin{table}[ht]
\caption{\textbf{Model configurations of \ours{} across the four model scales.}}
\label{tab:config}
\centering
\begin{adjustbox}{width=0.49\textwidth}
\begin{tabular}{l l c c c c}
\toprule
\multicolumn{2}{c}{\textbf{Setting} }&\textbf{S} & \textbf{M} & \textbf{L} & \textbf{X} \\
\midrule
\multicolumn{2}{l}{\textit{Backbone}} & & & & \\
Input & Resolution & 640 & 640 & 640 & 640 \\
\cline{2-6}
\multirow{2}{*}{Stage 1}
& RepVGG blocks & 4 & 4 & 4 & 4 \\

& Channels & 192 & 256 & 256 & 384 \\
\cline{2-6}
\multirow{4}{*}{Stage 2}
& Blocks & 6 & 6 & 8 & 8 \\
& Dim & 192 & 256 & 384 & 384 \\
& Heads & 3 & 4 & 6 & 6 \\
& FFN ratio & 4 & 4 & 4 & 6 \\
\cline{2-6}
\multirow{4}{*}{Stage 3}
& Blocks & 2 & 2 & 2 & 2 \\
& Dim & 192 & 256 & 384 & 384 \\
& Heads & 3 & 4 & 6 & 6 \\
& FFN ratio & 4 & 4 & 4 & 6 \\
\midrule
\multicolumn{2}{l}{\textit{Encoder}} & & & & \\
& Hidden dimension & 192 & 256 & 256 & 256 \\
\midrule
\multicolumn{2}{l}{\textit{Decoder}} & & & & \\
& Layers & 4 & 4 & 4 & 4 \\
& FFN dimension & 512 & 1024 & 1024 & 2048 \\
& Number of queries & 300 & 300 & 300 & 300 \\
\bottomrule
\end{tabular}
\end{adjustbox}
\end{table}

\section{Implementation Details}
\paragraph{Backbone Distillation.}

We distill each backbone before downstream training on ImageNet-1K~\citep{deng2009imagenet} and COCO \texttt{train2017}~\citep{lin2014microsoft}. The optimization procedure follows EdgeCrafter~\citep{liu2026edgecrafter}. The Base LR in Tab.~\ref{tab:suppl_distill_hp} denotes the reference learning rate for a total batch size of 1536. For a total batch size $B$, the actual peak learning rate is scaled according to $\mathrm{Base\ LR}\sqrt{B/1536}$. We linearly warm up the learning rate over five epochs, followed by cosine decay to $10^{-3}$ of the peak value. Each attention stage incorporates one register token~\citep{darcet2024vision}, following the finding in EdgeCrafter that register tokens benefit feature distillation. The resulting distilled backbone is used to initialize the detector, and the backbone obtained after detection training is subsequently transferred to instance segmentation.

\begin{table}[t]
\caption{\textbf{Hyperparameters for backbone distillation.}}
\label{tab:suppl_distill_hp}
\centering
\begin{adjustbox}{width=0.45\textwidth}
\begin{tabular}{l c c c c}
\toprule
\textbf{Setting} & \textbf{S} & \textbf{M} & \textbf{L} & \textbf{X} \\
\midrule
Teacher & ECTeacher-S & \multicolumn{3}{c}{ECTeacher-B} \\
\midrule
\multicolumn{5}{l}{\textit{Data and augmentation}} \\
Distillation data & \multicolumn{4}{c}{\makecell[c]{ImageNet-1K~\citep{deng2009imagenet} 
\\
COCO \texttt{train2017}~\citep{lin2014microsoft}}} \\
Input resolution & \multicolumn{4}{c}{$224\times224$} \\
Augmentation & \multicolumn{4}{c}{\makecell[c]{random resized crop, \\horizontal flip, color jitter,\\
              grayscale, Gaussian blur,  \\Mixup~\citep{zhang2018mixup}}}
 \\
\midrule
\multicolumn{5}{l}{\textit{Optimization}} \\
Optimizer & \multicolumn{4}{c}{LARS~\citep{you2017large}} \\
Epochs & \multicolumn{4}{c}{50} \\
Base LR & 4.0 & 4.0 & 9.0 & 9.0 \\
LR schedule & \multicolumn{4}{c}{\makecell[c]{5-epoch linear warm-up,\\ cosine decay to $10^{-3}$ of the peak}} \\
Weight decay & \multicolumn{4}{c}{$1\times10^{-6}$} \\
Total batch size & \multicolumn{4}{c}{128} \\
GPUs & \multicolumn{4}{c}{$2\times$ NVIDIA RTX 4090} \\
\bottomrule
\end{tabular}
\end{adjustbox}
\end{table}

\paragraph{Object Detection Training.}

Table~\ref{tab:suppl_det_hp} reports the training settings for object detection on COCO~\citep{lin2014microsoft}. We consider two training regimes. In the first, the detector is trained on COCO alone, starting from the distilled backbone. In the second, the distilled backbone is additionally pretrained on Objects365~\citep{shao2019objects365}, and the detector is subsequently fine-tuned on COCO using a shorter schedule. The table distinguishes the two regimes using the block headers without Objects365 pretraining and with Objects365 pretraining. Within each regime, training consists of a main phase with augmentation, followed by a short final phase in which augmentations are disabled. The mosaic~\citep{bochkovskiy2020yolov4} and Mixup~\citep{zhang2018mixup} epoch counts indicate the number of initial epochs for which each augmentation is applied.

\begin{table*}[t]
\caption{\textbf{Hyperparameters for object detection on COCO.} All variants
are trained on \texttt{train2017}, evaluated on \texttt{val2017}, and use an
input resolution of $640\times640$.}
\label{tab:suppl_det_hp}
\centering
\begin{adjustbox}{width=0.88\textwidth}
\begin{tabular}{l c c c c}
\toprule
\textbf{Setting} & \textbf{S} & \textbf{M} & \textbf{L} & \textbf{X} \\
\midrule
\multicolumn{5}{l}{\textit{Optimization}} \\
Optimizer & AdamW & AdamW & AdamW & AdamW \\
Base LR & $5\times10^{-4}$ & $5\times10^{-4}$ & $5\times10^{-4}$ & $5\times10^{-4}$ \\
Backbone LR, w/o O365 pretraining & $2.5\times10^{-5}$ & $2.5\times10^{-5}$ & $5\times10^{-6}$ & $2.5\times10^{-6}$ \\
Backbone LR, w/ O365 pretraining & $1.25\times10^{-5}$ & $1.25\times10^{-5}$ & $2.5\times10^{-6}$ & $2.5\times10^{-6}$ \\
LR decay & 0.5 & 0.5 & 0.5 & 0.5 \\
Weight decay & $1\times10^{-4}$ & $1\times10^{-4}$ & $1.25\times10^{-4}$ & $1.25\times10^{-4}$ \\
Total batch size & 32 & 32 & 32 & 32 \\
GPUs & \multicolumn{4}{c}{$4\times$ NVIDIA RTX 4090} \\
\midrule
\multicolumn{5}{l}{\textit{Schedule}} \\
\multicolumn{5}{l}{\quad\emph{without Objects365 pretraining}} \\
Epochs (w/ aug.) & 72 & 60 & 48 & 48 \\
Epochs (w/o aug.) & 2 & 2 & 2 & 2 \\
\quad Total epochs & 74 & 62 & 50 & 50 \\
\multicolumn{5}{l}{\quad\emph{with Objects365 pretraining}} \\
Epochs (w/ aug.) & 28 & 28 & 28 & 28 \\
Epochs (w/o aug.) & 2 & 2 & 2 & 2 \\
\quad Total epochs & 30 & 30 & 30 & 30 \\
\midrule
\multicolumn{5}{l}{\textit{Augmentation}} \\
\multicolumn{5}{l}{\quad\emph{without Objects365 pretraining}} \\
Mosaic probability & 0.75 & 0.75 & 0.75 & 0.75 \\
Mosaic epochs & 36 & 30 & 24 & 24 \\
Mixup probability & 0.75 & 0.75 & 0.75 & 0.75 \\
Mixup epochs & 36 & 30 & 24 & 24 \\
\multicolumn{5}{l}{\quad\emph{with Objects365 pretraining}} \\
Mosaic probability & 0.5 & 0.5 & 0.5 & 0.5 \\
Mosaic epochs & 6 & 6 & 6 & 6 \\
Mixup probability & 0.5 & 0.5 & 0.5 & 0.5 \\
Mixup epochs & 6 & 6 & 6 & 6 \\
\midrule
\multicolumn{5}{l}{\textit{Loss weights}} \\
$\lambda_{\mathrm{cls}}$ & 1 & 1 & 1 & 1 \\
$\lambda_{\ell_1}$ & 5 & 5 & 5 & 5 \\
$\lambda_{\mathrm{giou}}$ & 2 & 2 & 2 & 2 \\
$\lambda_{\mathrm{ddf}}$ & 1.5 & 1.5 & 1.5 & 1.5 \\
$\lambda_{\mathrm{fgl}}$ & 0.15 & 0.15 & 0.15 & 0.15 \\
\bottomrule
\end{tabular}
\end{adjustbox}
\end{table*}

\paragraph{Instance Segmentation Training.}

The instance segmentation models retain the backbone architecture, encoder, and data pipeline used for object detection. Accordingly, Table~\ref{tab:suppl_seg_hp} lists only the settings that differ from those in Tab.~\ref{tab:suppl_det_hp}. All omitted settings, including the optimizer, base learning rate, weight decay, and total batch size, remain unchanged. The loss weights and matcher costs are adjusted to accommodate the mask branch.

\begin{table*}[t]
\caption{\textbf{Hyperparameters specific to instance segmentation on COCO.}
All variants are trained on \texttt{train2017}, evaluated on
\texttt{val2017}, and use an input resolution of $640\times640$.}
\label{tab:suppl_seg_hp}
\centering
\begin{adjustbox}{width=0.88\textwidth}
\begin{tabular}{l c c c c}
\toprule
\textbf{Setting} & \textbf{S} & \textbf{M} & \textbf{L} & \textbf{X} \\
\midrule
\multicolumn{5}{l}{\textit{Optimization}} \\
Backbone LR, w/o O365 pretraining & $2.5\times10^{-5}$ & $2.5\times10^{-5}$ & $2.5\times10^{-6}$ & $2.5\times10^{-6}$ \\
Backbone LR, w/ O365 pretraining & $7.5\times10^{-6}$ & $7.5\times10^{-6}$ & $2.5\times10^{-6}$ & $2.5\times10^{-6}$ \\
\midrule
\multicolumn{5}{l}{\textit{Schedule}} \\
Epochs (w/ aug.) & 72 & 60 & 48 & 48 \\
Epochs (w/o aug.) & 2 & 2 & 2 & 2 \\
\quad Total epochs & {74} & {62} & {50} & {50} \\
\midrule
\multicolumn{5}{l}{\textit{Augmentation}} \\
Mosaic epochs & 36 & 30 & 24 & 24 \\
Mixup epochs & 36 & 30 & 24 & 24 \\
\multicolumn{5}{l}{\quad\emph{without Objects365 pretraining}} \\
Mosaic probability & 0.5 & 0.5 & 0.75 & 0.75 \\
Mixup probability & 0.5 & 0.5 & 0.75 & 0.75 \\
\multicolumn{5}{l}{\quad\emph{with Objects365 pretraining}} \\
Mosaic probability & 0.5 & 0.75 & 1 & 1 \\
Mixup probability & 0.5 & 0.75 & 1 & 1 \\
\midrule
\multicolumn{5}{l}{\textit{Loss weights}} \\
$\lambda_{\mathrm{cls}}$ & 2 & 2 & 2 & 2 \\
$\lambda_{\ell_1}$ & 1 & 1 & 1 & 1 \\
$\lambda_{\mathrm{giou}}$ & 1 & 1 & 1 & 1 \\
$\lambda_{\mathrm{mask\_ce}}$ & 5 & 5 & 5 & 5 \\
$\lambda_{\mathrm{mask\_dice}}$ & 5 & 5 & 5 & 5 \\
\bottomrule
\end{tabular}
\end{adjustbox}
\end{table*}

\section{Additional  Results}

\paragraph{Comparison without Objects365 Pretraining.}

Tab.~\ref{tab:suppl_cocodetection} compares \ours{} with recent real-time detectors on COCO~\citep{lin2014microsoft} without Objects365 pretraining~\citep{shao2019objects365}. Under this setting, \ours{} consistently outperforms ECDet~\citep{liu2026edgecrafter} across all model scales, with AP gains of $1.4$, $1.7$, $0.9$, and $1.1$ points for the S, M, L, and X variants, respectively. The improvements are more pronounced for small objects, with $\mathrm{AP}_S$ gains of $3.0$, $2.7$, $2.4$, and $4.1$ points over the corresponding ECDet variants. These results show that \ours{} improves detection accuracy, particularly for small objects.

Compared with the next larger RT-DETRv4 variant~\citep{liao2025rtdetrv4}, \ours{}-M achieves $56.0$ AP against $55.4$ for RT-DETRv4-L, while using $35\%$ fewer parameters ($20$M vs.\ $31$M) and lower latency ($7.71$ vs.\ $8.10$\,ms). Likewise, \ours{}-L reaches $57.9$ AP, surpassing RT-DETRv4-X at $57.0$ AP, with $47\%$ fewer parameters ($33$M vs.\ $62$M) and $1.25\times$ faster inference ($10.28$ vs.\ $12.90$\,ms). At the smallest scale, \ours{}-S achieves $53.1$ AP with $10$M parameters
and $5.20$\,ms latency, outperforming both D-FINE-M~\citep{peng2025dfine}
and DEIM-M~\cite{huang2025deim}, while requiring roughly half the parameters and lower inference latency.

\begin{table*}[!ht]
	\caption{\textbf{Performance comparison of real-time object detectors on COCO~\citep{lin2014microsoft} \texttt{val2017} without Objects365 pretraining.}
Latency is measured on an NVIDIA T4 GPU with a batch size of 1 using FP16 precision and TensorRT v10.6. Latency for NMS-based detectors includes NMS.}
	\label{tab:suppl_cocodetection}
	\begin{center}
		\begin{adjustbox}{width=0.99\textwidth}
			\begin{tabular}{l | crcc | ccc ccc}
				\toprule
				\hline
				Model & \#Epochs & \#Params. & GFLOPs & Latency (ms) & AP$^{val}$ & AP$^{val}_{50}$ & AP$^{val}_{75}$ & AP$^{val}_S$ & AP$^{val}_M$ & AP$^{val}_L$ \\
				\midrule
				\hline
				YOLOv10-S~\citep{wang2024yolov10} & 500 & 7M & 22 & 2.52 & 46.3 & 63.0 & 50.4 & 26.8 & 51.0 & 63.8 \\
				YOLO11-S~\citep{yolo11} & 500 & 9M & 22 & 7.05  & 46.6 & 63.4 & 50.3 & 28.7 & 51.3 & 64.1 \\
				YOLOv12-S-turbo~\citep{tian2025yolov12} & 600 & 9M & 19 & 8.14  & 47.6 & 64.5 & 51.5 & 28.3 & 52.7 & 65.9 \\
				RT-DETRv2-S~\citep{zhao2024detrs} & 120 & 20M & 60 & 4.61  & 48.1 & 65.1 & 52.1 & 30.2 & 51.5 & 63.9 \\
				D-FINE-S~\citep{peng2025dfine} & 124 & 10M & 25 & 3.60 & 48.5 & 65.6 & 52.6 & 29.1 & 52.2 & 65.4 \\
				{DEIM}-S~\citep{huang2025deim} & 132 & 10M & 25 & 3.60 & 49.0 & 65.9 & 53.1 & 30.4 & 52.6 & 65.7 \\
				{DEIMv2}-S~\citep{huang2025deimv2} & 132 & 10M & 50 & 5.78 & 50.9 & 68.4 & 55.1 & 31.3 & 55.3 & 70.2 \\
				RT-DETRv4-S~\citep{liao2025rtdetrv4} & 132 & 10M & 25 &  3.60 & 49.7 & 66.8 & 54.1 & 30.2 & 53.6 & 66.9 \\
                ECDet-S~\citep{liu2026edgecrafter} & 74 & 10M & 50 & 5.41 & 51.7 & 69.4 & 55.8 & 32.3 & 56.4 & 70.5 \\
                
				\rowcolor{blue!10}  \textbf{\ours{}-S} & 74 & 10M & 55 & 5.20 & \textbf{53.1} & \textbf{70.6} & \textbf{57.6} & \textbf{35.3} & \textbf{57.5} & \textbf{71.3} \\

				\midrule
				YOLOv10-M~\citep{wang2024yolov10} & 500 & 15M & 59 & 4.70 & 51.1 & 68.1 & 55.8 & 33.8 & 56.5 & 67.0 \\
				YOLO11-M~\citep{yolo11} & 500 & 20M & 68 & 9.02 & 51.2 & 67.9 & 55.3 & 33.0 & 56.7 & 67.5 \\
				YOLOv12-M-turbo~\citep{tian2025yolov12} & 600 & 20M & 60 & 10.75 & 52.5 & 69.9 & 57.1 & 35.2 & 57.8 & 69.7 \\
				RT-DETRv2-M~\citep{zhao2024detrs} & 120 & 31M & 92 & 6.91  & 49.9 & 67.5 & 54.1 & 32.0 & 53.2 & 66.5 \\
				D-FINE-M~\citep{peng2025dfine} & 124 & 19M & 57 & 5.66  & 52.3 & 69.8 & 56.4 & 33.2 & 56.5 & 70.2 \\
				DEIM-M~\citep{huang2025deim} & 102 & 19M & 57 & 5.66 & 52.7 & 70.0 & 57.3 & 35.3 & 56.7 & 69.5 \\
				{DEIMv2}-M~\citep{huang2025deimv2} & 102 & 18M & 84 & 8.80 & 53.0 & 70.2 & 57.6 & 34.2 & 57.4 & 71.5 \\
				RT-DETRv4-M~\citep{liao2025rtdetrv4} &  102& 19M & 57 & 5.66  & 53.5 & 71.1 & 58.1 & 34.9 & 57.7 & 72.1 \\
               ECDet-M~\citep{liu2026edgecrafter} & 62 & 19M & 85 & 7.98 & 54.3 & 72.2 & 58.7 & 35.9 & 59.1 & 72.7 \\

				\rowcolor{blue!10} \textbf{{\ours{}}-M} & 62 & 20M & 99 & 7.71 & \textbf{56.0} & \textbf{73.7} & \textbf{60.7} & \textbf{38.6} & \textbf{60.3} & \textbf{73.6} \\

				\midrule
				YOLOv10-L~\citep{wang2024yolov10} & 500 & 24M & 120 & 7.38 & 53.2 & 70.1 & 58.1 & 35.8 & 58.5 & 69.4 \\
				YOLO11-L~\citep{yolo11} & 500 & 25M & 87 & 10.34 & 53.4 & 70.1 & 58.2 & 35.6 & 59.1 & 69.2 \\
				YOLOv12-L-turbo~\citep{tian2025yolov12} & 600 & 27M & 82 & 14.39 & 53.8 & 71.0 & 58.6 & 36.9 & 59.4 & 71.0 \\
				RT-DETRv2-L~\citep{zhao2024detrs} & 72 & 42M & 136 & 9.29 & 53.4 & 71.6 & 57.4 & 36.1 & 57.9 & 70.8 \\
				D-FINE-L~\citep{peng2025dfine} & 74 & 31M & 91 & 8.10 & 54.0 & 71.6 & 58.4 & 36.5 & 58.0 & 71.9 \\
				DEIM-L~\citep{huang2025deim} & 58 & 31M & 91 & 8.10 & 54.7 & 72.4 & 59.4 & 36.9 & 59.6 & 71.8 \\
				{DEIMv2}-L~\citep{huang2025deimv2} & 68 & 32M & 144 & 10.47 & 56.0 & 73.5 & 61.1 & 37.6 & 60.9 & 74.9 \\
				RT-DETRv4-L~\citep{liao2025rtdetrv4}& 58 & 31M & 91 & 8.10 & 55.4 & 73.0 & 60.3  & 37.1 & 60.1 & 72.9 \\
               
                ECDet-L~\citep{liu2026edgecrafter} & 50 & 33M & 147 & 10.49 & 57.0 & 75.1 & 61.7 & 38.7 & 62.5 & 75.0 \\

				\rowcolor{blue!10} \textbf{\ours{}-L} & 50 & 33M & 152 & 10.28 & \textbf{57.9} & \textbf{75.7} & \textbf{63.0} & \textbf{41.1} & \textbf{62.7} & \textbf{74.8} \\

				\midrule
				YOLOv10-X~\citep{wang2024yolov10} & 500 & 30M & 160 & 10.47 & 54.4 & 71.3 & 59.3 & 37.0 & 59.8 & 70.9 \\
				YOLO11-X~\citep{yolo11} & 500 & 57M & 195 & 15.36 & 54.7 & 71.6 & 59.5 & 37.7 & 59.7 & 70.2 \\
				YOLOv12-X-turbo~\citep{tian2025yolov12} & 600 & 59M & 185 & 21.58 & 55.4 & 72.5 & 60.3 & 38.9 & 60.8 & 70.9 \\
				RT-DETRv2-X~\citep{zhao2024detrs} & 72 & 76M & 259 & 13.88 & 54.3 & 72.8 & 58.8 & 35.8 & 58.8 & 72.1 \\
				D-FINE-X~\citep{peng2025dfine} & 74 & 62M & 202 & 12.90 & 55.8 & 73.7 & 60.2 & 37.3 & 60.5 & 73.4 \\
				DEIM-X~\citep{huang2025deim} & 58 & 62M & 202 & 12.90 & 56.5 & 74.0 & 61.5 & 38.8 & 61.4 & 74.2 \\
				{DEIMv2}-X~\citep{huang2025deimv2} & 58 & 50M & 200 & 13.75 & 57.8 & 75.3 & 63.2 & 39.1 & 62.9 & 75.9 \\
				RT-DETRv4-X~\citep{liao2025rtdetrv4} & 58 & 62M & 202 & 12.90  & 57.0 & 74.6 & 62.1 & 39.5 & 61.9 & 74.8 \\
				
            ECDet-X~\citep{liu2026edgecrafter}& 50 & 49M & 204 & 12.70 & 57.9 & 76.0 & 62.9 & 38.7 & 63.4 & 76.1  \\

				\rowcolor{blue!10} \textbf{\ours{}-X} & 50 & 52M & 261 &  13.91& \textbf{59.0} & \textbf{76.7} &  \textbf{64.4} &  \textbf{42.8} & \textbf{63.9} & \textbf{75.6}  \\

				\bottomrule
			\end{tabular}
		\end{adjustbox}
	\end{center}
\end{table*}

\paragraph{Qualitative Results}

\begin{figure*}[t]
\centering
\includegraphics[width=\linewidth]{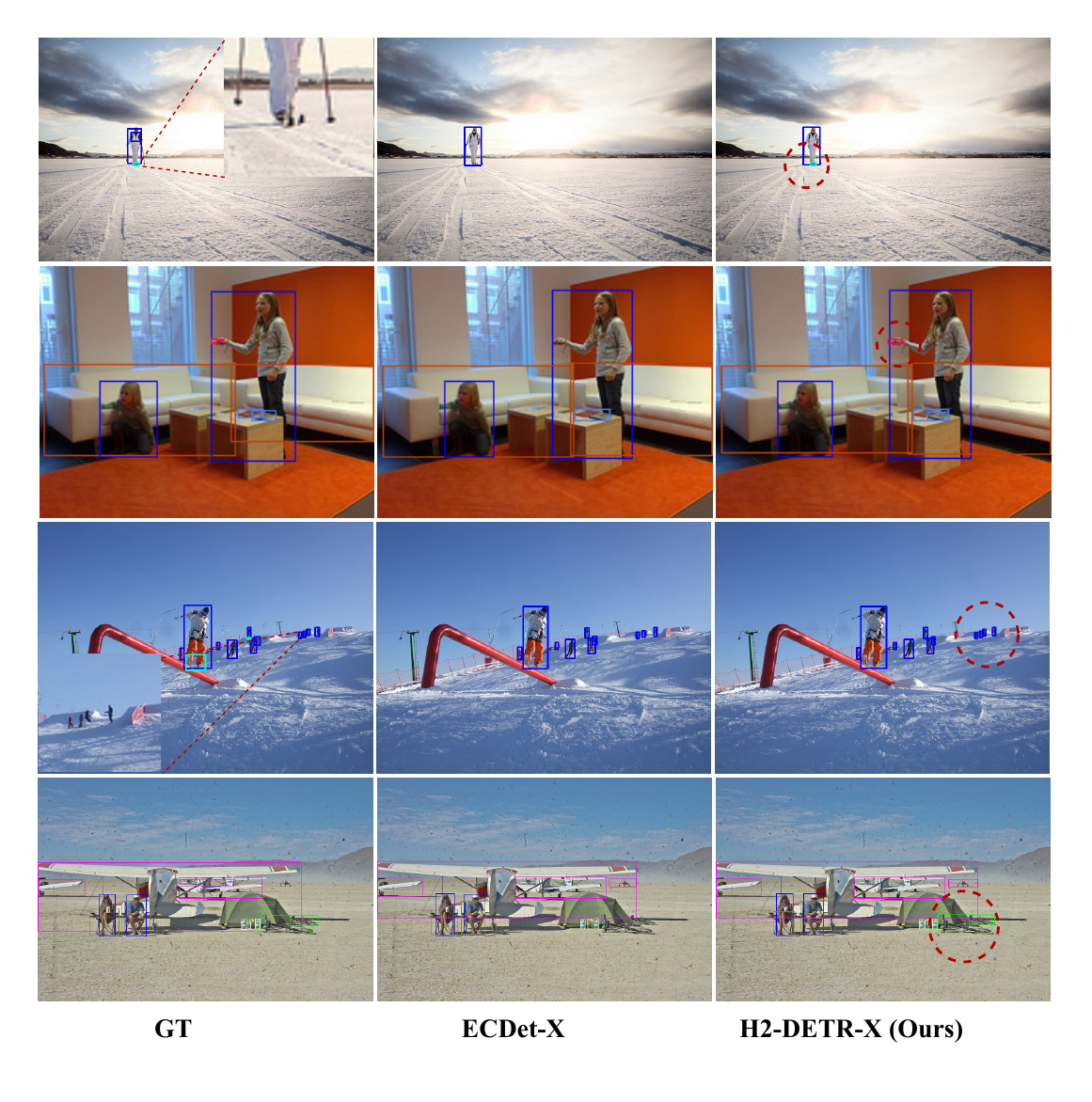}
\caption{\textbf{Qualitative comparison of \ours{}-X and ECDet-X.} Each row
shows the ground-truth annotations (GT), detections by ECDet-X, and detections
by \ours{}-X for the same image. Only detections with confidence scores above
$0.4$ are shown. The red dashed circles highlight small or distant objects
detected by \ours{}-X but missed by ECDet-X.}
\label{fig:suppl_visualization}
\end{figure*}

Figure~\ref{fig:suppl_visualization} compares the detection results of
\ours{}-X and ECDet-X~\citep{liu2026edgecrafter} on images containing small
or distant objects. The red dashed circles highlight regions where
\ours{} detects objects that are missed by ECDet-X.

\end{document}